\documentclass[10pt,twocolumn,letterpaper]{article}
\usepackage{preprint}
\usepackage[T1]{fontenc}
\usepackage{microtype}
\usepackage{placeins,multirow}
\usepackage{tikz}
\usetikzlibrary{arrows.meta,calc,decorations.pathreplacing}
\usepackage{pgfplots}
\pgfplotsset{compat=1.17}

\definecolor{tcstate}{HTML}{D55E00}
\definecolor{tcprefix}{HTML}{0072B2}
\definecolor{tcenergy}{HTML}{009E73}
\definecolor{tctrain}{HTML}{6A3D9A}
\definecolor{tcgray}{HTML}{6E6E6E}
\definecolor{linkblue}{rgb}{0.21,0.49,0.74}
\usepackage[pagebackref,breaklinks,colorlinks,allcolors=linkblue]{hyperref}
\hypersetup{
  pdftitle={TriCycleJEPA: Committing Skeleton Tokens to a Recurrent Tri-Modal Human State},
  pdfauthor={Xinshun Wang, Yangting Lin, Jincheng Li, Zhichao Deng, Jingcai Guo, Bin Ren, Radu Timofte, Mengyuan Liu}
}
\title{TriCycleJEPA: Committing Skeleton Tokens\\
       to a Recurrent Tri-Modal Human State}
\author{Xinshun Wang\textsuperscript{1}\quad
  Yangting Lin\textsuperscript{1}\quad
  Jincheng Li\textsuperscript{1}\quad
  Zhichao Deng\textsuperscript{1}\\[3pt]
  Jingcai Guo\textsuperscript{2}\quad
  Bin Ren\textsuperscript{3}\quad
  Radu Timofte\textsuperscript{4}\quad
  Mengyuan Liu\textsuperscript{1}\\[7pt]
  {\normalsize\textsuperscript{1}Peking University\qquad
   \textsuperscript{2}Hong Kong Polytechnic University}\\[2pt]
  {\normalsize\textsuperscript{3}Mohamed bin Zayed University of Artificial Intelligence\qquad
   \textsuperscript{4}University of Wurzburg}}

\begin{document}
\maketitle
\begin{abstract}
Autoregressive skeleton models unify 3-D pose estimation, forecasting and in-betweening through discrete code generation. We present TriCycleJEPA, which couples code commitment with a recurrent human state trained by tri-modal joint-embedding prediction. Frame-level transitions advance the state, and joint-level corrections incorporate selected codes. Two training-only cycles across motion, pose-indexed appearance and language predict frozen target representations. At inference, state readouts and candidate-conditioned one-step predictions score alternatives in a joint video--motion codebook. Each selected code updates both the autoregressive prefix and the state used to evaluate later candidates. Across five training seeds, TriCycleJEPA achieves $49.728\pm0.184$\,mm MPJPE on Human3.6M pose estimation, improving over a matched Superman Qwen3 baseline by 1.674\,mm. Controlled comparisons establish a 0.563\,mm gain from code feedback beyond energy-guided selection and a 0.675\,mm gain from recurrent state over a prefix-based reranker under the same cycle supervision. A factorial analysis shows that composed cross-modal prediction strengthens the benefit of recurrence. The complete model also improves forecasting and in-betweening on Human3.6M and zero-shot transfer to 3DPW.
\end{abstract}

\section{Introduction}
\label{sec:introduction}

\begin{figure*}[t]
  \centering
  \includegraphics[width=\textwidth]{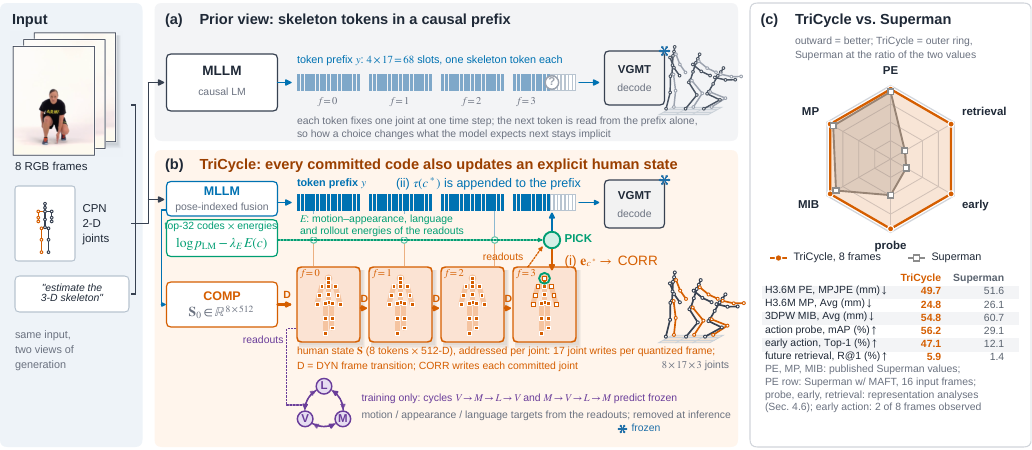}
  \caption{\textbf{Committing skeleton codes to a recurrent human state.} \textbf{(a)}~Skeleton MLLMs predict from inputs and a causal prefix. \textbf{(b)}~TriCycleJEPA also writes each code into a persistent state for subsequent candidate evaluation; training-only tri-modal prediction supervises its readouts. \textbf{(c)}~Original single-checkpoint/reference comparison with Superman: TriCycleJEPA is the outer ring, Superman lies at their value ratio, and outward is better; the table gives values and provenance. $\ast$: frozen modules. Frames: public-domain U.S.\ Army footage (Wikimedia Commons); other illustrations are schematic.}
  \label{fig:teaser}
\end{figure*}

\begin{figure*}[t]
  \centering
  \input{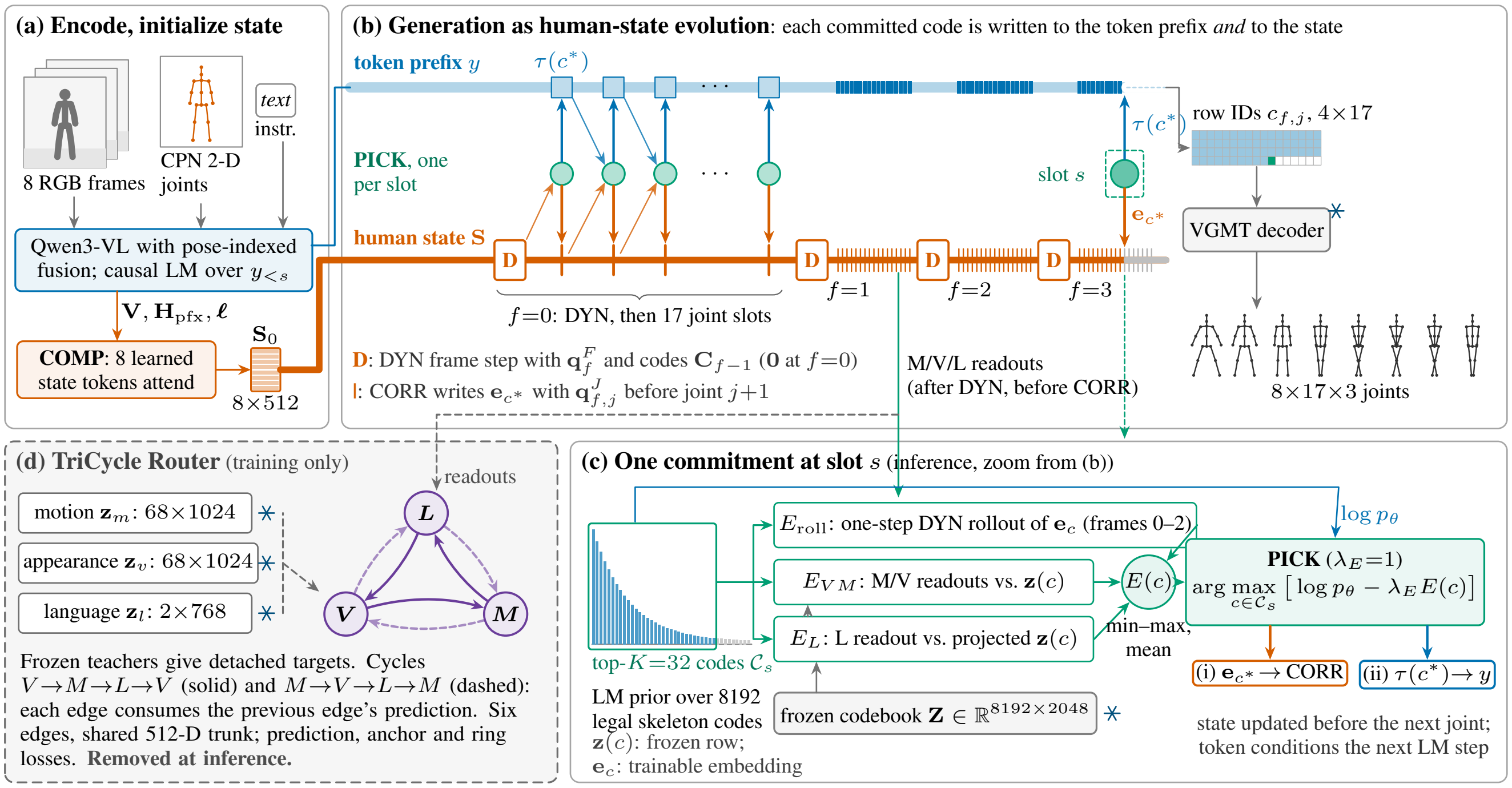}
  \caption{\textbf{TriCycleJEPA couples state supervision, candidate evaluation and code commitment.} \textbf{(a)}~COMP initializes $\mathbf S_0\in\mathbb R^{8\times512}$ from pose-indexed video features, prefix hidden states and the instruction. \textbf{(b)}~Each of the $4\times17=68$ decisions updates the token prefix (blue) and, through CORR, the recurrent state (orange). The prefix supplies the next LM prior; the state supplies candidate energies. DYN (``D'') advances the state at frame boundaries, and VGMT decodes the completed code grid into $8\times17\times3$ joints. \textbf{(c)}~Motion--appearance, language and one-step rollout energies evaluate the top-32 legal codes. PICK combines these scores with the LM prior and commits the winner. \textbf{(d)}~During training, a six-edge Router composes two directed tri-modal cycles over the state readouts, supervised by frozen motion, appearance and language targets. Router and teachers are removed at inference; state transitions and readouts remain. Colours indicate state (orange), prefix and LM (blue), selection (green), and training-only prediction (purple). $\ast$ marks frozen modules. Frames, people and skeletons are schematic drawings.}
  \label{fig:architecture}
\end{figure*}

Human-motion perception and forecasting connect body configuration, temporal evolution and visual context, supporting interaction timing in human--robot collaboration~\cite{hoffman2023inferring,kedia2023manicast,kedia2024interact}. Discrete skeleton generation provides a common interface: observations and an instruction condition codes that decode into a 3-D motion sequence.

Recent models learn reusable skeleton representations~\cite{zhu2023motionbert,wang2024sic,liu2025human} and integrate motion into language-based generation~\cite{jiang2023motiongpt,zhu2026motiongpt3}. Superman~\cite{wang2026superman} grounds its Vision-Guided Motion Tokenizer (VGMT) jointly in visual and skeletal features, unifying pose estimation, forecasting and in-betweening. Each selected code commits a joint at an output time step. The autoregressive prefix records these decisions; we ask how an explicitly supervised human state can make this history more effective for evaluating subsequent alternatives.

TriCycleJEPA couples code commitment, state learning and candidate selection (Fig.~\ref{fig:teaser}). Joint-embedding prediction supplies the learning principle~\cite{assran2023ijepa,bardes2024vjepa}; multimodal human representations connect visual, geometric and linguistic evidence~\cite{delmas2024poseembroider}; and latent predictive models use successor estimates for selection~\cite{assran2025vjepa2}. We connect these principles through one recurrent state: its tri-modal readouts evaluate candidates, and each selected code updates it before the next decision.

The state evolves at two granularities (Fig.~\ref{fig:architecture}): DYN advances quantized frames, and CORR incorporates selected joint codes. During training, a Router composes $V\!\rightarrow\!M\!\rightarrow\!L\!\rightarrow\!V$ and $M\!\rightarrow\!V\!\rightarrow\!L\!\rightarrow\!M$ predictions against frozen appearance, motion and language targets. During decoding, state readouts score the top-32 legal VGMT codes, and the shared DYN evaluates candidate-conditioned successors. PICK combines these energies with the LM prior and writes the winner to both prefix and state. Tri-modal supervision thereby shapes a representation that participates in generation and evolves with its decisions.

With eight input frames, TriCycleJEPA achieves $49.728\pm0.184$\,mm MPJPE on Human3.6M~\cite{ionescu2013h36m} (mean $\pm$ SD, five seeds), versus $51.402\pm0.202$\,mm for Superman Qwen3 with matched backbone, inputs and base training recipe. The paired gain is 1.674\,mm (95\% CI: $[1.618,1.730]$; Tab.~\ref{tab:seeds}). Code feedback adds 0.563\,mm beyond energy selection, and a retrained recurrent-state model gains 0.675\,mm over a prefix reranker with the same cycle supervision and VM+L scoring. Factorial analysis shows positive interaction between recurrence and composed prediction across all three tasks (Tab.~\ref{tab:mechanism}). The complete model also improves matched-baseline motion prediction and in-betweening on Human3.6M and zero-shot 3DPW~\cite{vonmarcard2018threedpw} (Tab.~\ref{tab:matched}).

Our contributions are:
\begin{itemize}
    \item \textbf{Recurrent state for code commitment.} We couple skeleton-token decoding to an explicit human state through frame-level transitions and joint-level corrections. Every selected code updates the state used to evaluate subsequent candidates, providing gains beyond energy selection and prefix-based reranking.
    \item \textbf{Tri-modal prediction for the decoding state.} Two composed prediction cycles supervise the state's motion, appearance and language readouts with frozen targets. This training design strengthens the benefit of recurrence while keeping the Router and teachers outside the deployed decoder.
    \item \textbf{Shared prediction and selection mechanisms.} We use the joint video--motion codebook to ground candidate compatibility and the shared state transition to evaluate candidate successors. Selection commits the winner to both decoding histories, linking the learned representation to the motion it generates.
\end{itemize}

\section{Related Work}
\label{sec:related_work}

\paragraph{Unified skeleton models and motion tokens.}
MotionBERT learns a unified representation across human-motion tasks~\cite{zhu2023motionbert}, and Skeleton-in-Context and Human-in-Context transfer across skeleton tasks and domains through in-context sequence modeling~\cite{wang2024sic,liu2025human}. MotionGPT treats human motion as a token language~\cite{jiang2023motiongpt}, and MotionGPT3 models motion as a second modality in a separate continuous-latent branch beside the language model~\cite{zhu2026motiongpt3}. Superman~\cite{wang2026superman} is the closest work: its Vision-Guided Motion Tokenizer (VGMT) grounds a discrete skeleton vocabulary jointly in visual and skeletal features, and a single multimodal language model (Qwen2.5-VL-7B) handles pose estimation, motion prediction and in-betweening as token generation. TriCycle builds on this joint video--motion vocabulary and the unified token interface, and adds an explicit recurrent state that each selected code updates, training-time directed prediction that shapes this state, and energy-guided commitment of every code.

\paragraph{Multimodal human-pose representations.}
LocLLM localizes human keypoints with a large language model from an image and textual instructions~\cite{wang2024locllm}, and PoseLLaVA and UniPose connect 3-D pose estimation, generation and editing to multimodal language models~\cite{feng2025posellava,li2025unipose}. PoseEmbroider aggregates any subset of image, 3-D pose and text views into a global pose embedding trained with contrastive reprojection~\cite{delmas2024poseembroider}. These works target a rich representation of a pose; TriCycle instead uses pose-indexed appearance, 3-D motion and temporally segmented language as directed prediction targets for a state that evolves slot by slot during generation.

\paragraph{Joint-embedding prediction and latent world models.}
I-JEPA predicts representations of masked image regions from visible context, establishing latent-target prediction as an alternative to pixel reconstruction~\cite{assran2023ijepa}. V-JEPA extends feature prediction to video and learns features sensitive to both appearance and motion~\cite{bardes2024vjepa}, and V-JEPA~2 couples video pretraining with an action-conditioned latent model for physical prediction and robot planning~\cite{assran2025vjepa2}. TriCycle adopts prediction in representation space with frozen, human-centric motion, appearance and language targets, composes the predictions into directed cycles, and couples the resulting state to a discrete skeleton codebook used online for code selection.

\paragraph{Human-state prediction for interaction.}
Anticipating human intent and action is a long-standing requirement for collaboration~\cite{hoffman2023inferring}. Interactive latent-dynamics models represent coupled human--robot behavior~\cite{prasad2022mild}, ManiCast feeds cost-aware human forecasts to a model-predictive controller~\cite{kedia2023manicast}, and InteRACT predicts human intent conditioned on planned robot actions~\cite{kedia2024interact}. These works motivate accurate, temporally structured human-state models as a perceptual substrate; our experiments concern pose and motion benchmarks.

\section{Method}
\label{sec:method}

TriCycleJEPA couples an autoregressive prefix, which supplies the language-model prior, with a recurrent human state for multimodal compatibility and successor prediction. Each selected code updates both. Tri-modal joint-embedding prediction supervises the state readouts used for selection (Fig.~\ref{fig:architecture}).

\subsection{Problem Setup and Token Interface}
\label{sec:setup}
Let $x$ denote the task observations and instruction, and $y_{<s}$ the skeleton tokens generated before slot $s$. Pose estimation conditions on RGB frames and detected 2-D joints; forecasting conditions on observed 3-D pose history; and in-betweening conditions on boundary poses. Observed skeletons enter the conditioning prefix through the motion-token interface. The decoder selects discrete codes that VGMT~\cite{wang2026superman} maps to a 3-D motion sequence. We detail the eight-frame pose-estimation configuration below: $T=8$ RGB frames and CPN 2-D detections provide the observations, the Qwen3-VL processor retains $T_{\mathrm{keep}}=4$ RGB frames, and VGMT represents the output with $T_q=4$ quantized motion frames. RGB sampling and motion quantization define separate time indices.

Each quantized frame has $J=17$ joints, giving $S=T_qJ=68$ frame-major slots $s=17f+j$, with $f\in\{0,\ldots,3\}$ and $j\in\{0,\ldots,16\}$. At slot $(f,j)$, the model chooses a row $c_{f,j}\in\!\{0,\ldots,8191\}$ of the frozen joint video--motion codebook $\mathbf Z\in\mathbb R^{8192\times2048}$. Its motion and appearance halves each have width 1024. A fixed map $\tau(c)$ converts a codebook row ID to its skeleton-token ID in the language-model vocabulary. The frozen VGMT decoder converts the completed $4\times17$ code grid into $8\times17\times3$ joint coordinates.

We use \emph{commitment} to mean selecting a code and incorporating it into the generation history. Before a selection, the decoder has the task inputs, the current prefix and the state updated by all preceding commitments. Each selection closes two feedback paths: its token extends the prefix, and its embedding updates the persistent state before the next slot.

\subsection{Recurrent Human State}
\label{sec:state}
For video-conditioned pose estimation, pose-indexed fusion writes local joint evidence into Qwen3-VL visual tokens. COMP initializes the human state from these features $\mathbf V$, the conditioning-prefix hidden states $\mathbf H_{\mathrm{pfx}}$ before the first generated skeleton token, and their pooled language intent $\boldsymbol\ell$. Separate adapters project the features to width 512, and eight learned state tokens cross-attend to them, producing a sample-specific state $\mathbf S_0\in\mathbb R^{8\times512}$. Frame and joint queries give this compact state anatomically and temporally addressed readouts.

The state evolves at two granularities. DYN advances it to a quantized output frame using a frame query $\mathbf q_f^F$ and the preceding frame's completed code embeddings. CORR incorporates a selected code at its joint address $\mathbf q_{f,j}^J$. QRY supplies these learned addresses, including the identities of the 17 joints. The recurrence is
\begin{equation}
\begin{aligned}
\mathbf S_0 &= \operatorname{COMP}(\mathbf V,\mathbf H_{\mathrm{pfx}},\boldsymbol\ell),\\
\mathbf S^{0,0} &= \operatorname{DYN}(\mathbf S_0,\mathbf q^F_0,\mathbf 0),\\
\mathbf S^{f,0} &= \operatorname{DYN}(\mathbf S^{f-1,17},\mathbf q^F_f,\mathbf C_{f-1}),\quad f>0,\\
\mathbf S^{f,j+1} &= \operatorname{CORR}(\mathbf S^{f,j},\mathbf q^J_{f,j},\mathbf e_{c_{f,j}}).
\end{aligned}
\label{eq:state}
\end{equation}
Here $\mathbf e_c$ is the trainable CODE embedding of row $c$, and $\mathbf C_{f-1}\in\mathbb R^{17\times2048}$ collects the embeddings committed in the preceding frame. The first DYN step uses an all-zero beginning-of-sequence context. The eight-frame configuration executes four frame transitions and 68 joint corrections. CORR makes each joint decision available to the next slot; DYN carries both the corrected state and the completed frame's codes into the next frame. These are the two routes by which committed codes shape subsequent state predictions.

Motion, appearance and language heads read from the current state at the requested output address. During decoding, their predictions $\widehat{\mathbf m}_s$, $\widehat{\mathbf v}_s$ and $\widehat{\boldsymbol\ell}_s$ provide the quantities used to score candidates. The same heads receive tri-modal predictive supervision during training.

\subsection{Tri-Modal Joint-Embedding Prediction}
\label{sec:tricycle}
TriCycleJEPA learns the decoding state by predicting target representations across motion ($M$), pose-indexed appearance ($V$) and temporally segmented language ($L$). Frozen teachers construct detached targets $\mathbf z_m\in\mathbb R^{68\times1024}$ from 3-D motion, $\mathbf z_v\in\mathbb R^{68\times1024}$ from the full RGB clip and pose coordinates, and $\mathbf z_l\in\mathbb R^{2\times768}$ from two language segments. This instantiates joint-embedding prediction~\cite{assran2023ijepa,bardes2024vjepa} on a recurrent state: the student predicts teacher representations from the observations and code history, and gradients update the student while the targets remain fixed.

The training-only Router contains six directed mappings $R_{A\to B}$, with a shared 512-D trunk and direction-specific projections. Starting from the state readouts, it composes two three-modality cycles (suppressing output-address indices):
\begin{equation}
\begin{aligned}
\widehat{\mathbf v}_{\circlearrowleft}
&=R_{L\to V}\!\left(R_{M\to L}\!\left(R_{V\to M}(\widehat{\mathbf v})\right)\right),\\
\widehat{\mathbf m}_{\circlearrowleft}
&=R_{L\to M}\!\left(R_{V\to L}\!\left(R_{M\to V}(\widehat{\mathbf m})\right)\right).
\end{aligned}
\label{eq:cycles}
\end{equation}
Each intermediate prediction becomes the input to the next mapping. Prediction, anchor and ring terms train the state and its readouts to retain information through both composed paths. The supervision therefore connects modalities through the student's predictions, making the shared state useful for the motion, appearance and language comparisons performed at decoding time.

Targets are addressed by the four VGMT output frames. At frame $f$, the teacher-forced training trace applies DYN and reads the 17 motion and appearance predictions before performing that frame's CORR updates. Motion and appearance targets align per $(f,j)$; language segment 0 supervises frames 0--1 and segment 1 supervises frames 2--3. The Router traverses modalities at a fixed output horizon, while DYN advances the frame index. Full-clip teacher features supply training targets through stopped gradients. At inference, COMP, DYN, CORR and the state readouts remain; the teachers and Router are removed.

\subsection{Codebook-Grounded Candidate Energy}
\label{sec:energy}
At slot $s$, the language model proposes a candidate set $\mathcal C_s$ containing the top $K=32$ codes among the 8192 mapped skeleton tokens. Candidate evaluation uses the current state, after all earlier commitments. Each code has two complementary representations: the frozen codebook row $\mathbf z(c)$ supplies its learned motion--appearance features for compatibility scoring, and the trainable embedding $\mathbf e_c$ supplies its identity to candidate rollout and state correction.

Three energies connect state prediction to code selection. $E_{VM}$ evaluates compatibility between $\widehat{\mathbf m}_s$, $\widehat{\mathbf v}_s$ and the corresponding motion and appearance halves of $\mathbf z(c)$. $E_L$ projects the candidate's motion half into the 768-D language space and evaluates cosine compatibility with $\widehat{\boldsymbol\ell}_s$. Both terms ground selection in the representations supervised by tri-modal prediction.

$E_{\mathrm{roll}}$ evaluates a candidate's one-step successor. The decoder temporarily inserts $\mathbf e_c$ into the partial frame, applies the shared DYN and scores the successor readouts. This reuses the frame transition that carries committed motion forward. Candidate branches are evaluated from the current history without updating the persistent state. Rollout operates in the first three quantized frames ($3\times17=51$ slots); the terminal frame has zero rollout energy. Each energy channel is min--max normalized within the candidate set before fusion:
\begin{equation}
\begin{aligned}
\bar E_r(c)&=\operatorname{mm}_{\mathcal C_s}[E_r](c),\\
E(c)&=\tfrac{1}{3}\textstyle\sum_{r\in\{VM,L,\mathrm{roll}\}}\bar E_r(c).
\end{aligned}
\label{eq:energy}
\end{equation}
Here $\operatorname{mm}_{\mathcal C_s}$ puts the three channels on a common ranking scale across legal alternatives.

\subsection{PICK and Dual Writeback}
\label{sec:pick}
PICK combines the language-model prior with the state-dependent energy, using the inference coefficient $\lambda_E=1$:
\begin{equation}
\begin{aligned}
c_s^*&=\arg\max_{c\in\mathcal C_s}
\left[\log p_\theta\!\left(\tau(c)\mid x,y_{<s}\right)-\lambda_E E_s(c;\mathbf S)\right],\\
y_{\le s}&=[y_{<s};\tau(c_s^*)],\qquad
\mathbf S\leftarrow\operatorname{CORR}(\mathbf S,\mathbf q^J_s,\mathbf e_{c_s^*}).
\end{aligned}
\label{eq:pick}
\end{equation}
The notation $E_s(c;\mathbf S)$ makes explicit the dependence of Eq.~\eqref{eq:energy} on the slot and its current state. The two assignments in Eq.~\eqref{eq:pick} commit the same decision to distinct computational paths. Appending $\tau(c_s^*)$ changes the prefix used for the next LM prediction. Applying CORR with $\mathbf e_{c_s^*}$ changes the state used for subsequent candidate energies. At a frame boundary, the completed code embeddings additionally enter DYN. The learned state thus affects output through code selection, and the selected codes in turn determine its subsequent evolution.

Each slot follows a read--evaluate--commit order: compute LM logits and state readouts; score the top-32 alternatives, including temporary successor predictions; select one code; and update the prefix and state. All candidates share the same pre-selection state. Only the winner is written back. After the last joint, the completed frame becomes the next DYN context; after the final frame, VGMT decodes the accumulated code grid.

\subsection{Training Objective}
\label{sec:objective}
Training jointly optimizes skeleton-token modeling, tri-modal prediction and candidate-scoring interfaces. DYN and CORR use ground-truth code embeddings for frame context and joint corrections during teacher forcing, and selected codes at inference. The objective is
\begin{equation}
\begin{aligned}
\mathcal L_{\mathrm{train}}&=\mathcal L_{\mathrm{CE}}
+\lambda_{\mathrm{pred}}\mathcal L_{\mathrm{pred}}
+\lambda_{\mathrm{anchor}}\mathcal L_{\mathrm{anchor}}\\
&\quad+\lambda_{\mathrm{ring}}\mathcal L_{\mathrm{ring}}
+\lambda_{\mathrm{roll}}\mathcal L_{\mathrm{roll}}\\
&\quad+\lambda_{\mathrm{code}}\mathcal L_{\mathrm{code}}
+\lambda_{\mathrm{sem}}\mathcal L_{\mathrm{sem}},
\end{aligned}
\label{eq:objective}
\end{equation}
with $\lambda_{\mathrm{pred}}=0.10$, $\lambda_{\mathrm{anchor}}=\lambda_{\mathrm{ring}}=\lambda_{\mathrm{roll}}=\lambda_{\mathrm{code}}=0.05$ and $\lambda_{\mathrm{sem}}=0.02$. $\mathcal L_{\mathrm{CE}}$ trains the token predictor. Prediction and anchor terms tie student predictions to frozen targets; the ring term supervises composed cycles. Rollout, code and semantic terms train the transition and candidate-scoring interfaces. These coefficients weight training objectives; $\lambda_E$ in Eq.~\eqref{eq:pick} controls inference-time selection.

\section{Experiments}
\label{sec:experiments}
We test matched task performance, isolate code feedback and the interaction between recurrence and tri-modal supervision, and examine the learned representation. Table~\ref{tab:seeds} reports five-seed PE statistics; the remaining tables report single-checkpoint evaluations.

\begin{table*}[t]
  \caption{Task accuracy (MPJPE, mm; $\downarrow$). MP/MIB columns average the evaluated transition. Published references retain their source settings~\cite{wang2026superman}; Superman uses Qwen2.5-VL-7B and MAFT for PE. Controlled runs share Qwen3-VL-8B, task inputs and the base training recipe. PE uses 16 input frames in the reference rows and 8 in the controlled rows. All controlled entries are single-checkpoint results; five-seed PE results appear in Tab.~\ref{tab:seeds}.}
  \label{tab:matched}
  \centering
  \small
  \setlength{\tabcolsep}{6pt}
  \begin{tabular}{lccccc}
    \toprule
    & \multicolumn{3}{c}{Human3.6M} & \multicolumn{2}{c}{3DPW (zero-shot)} \\
    \cmidrule(lr){2-4}\cmidrule(lr){5-6}
    Method & PE & MP Avg. & MIB Avg. & MP Avg. & MIB Avg. \\
    \midrule
    \multicolumn{6}{l}{\emph{Published references}} \\
    MotionBERT~\cite{zhu2023motionbert} & 56.70 & 29.94 & 42.37 & 164.96 & 123.05 \\
    Skeleton-in-Context~\cite{wang2024sic} & 55.57 & 33.42 & 31.27 & 140.71 & 103.97 \\
    Human-in-Context~\cite{liu2025human} & 53.86 & 26.66 & 31.13 & 141.90 & 108.54 \\
    MotionGPT~\cite{jiang2023motiongpt} & -- & 48.81 & 52.96 & 292.87 & 234.39 \\
    MotionGPT3~\cite{zhu2026motiongpt3} & -- & 42.30 & 47.66 & 228.17 & 180.10 \\
    Superman~\cite{wang2026superman} & 51.61 & 26.13 & 30.61 & 62.05 & 60.68 \\
    \midrule
    \multicolumn{6}{l}{\emph{Controlled Qwen3 comparisons (our runs)}} \\
    Superman Qwen3, native AR & 51.384 & 26.06 & 30.41 & 61.73 & 59.84 \\
    Shared-front AR, CE only & 51.178 & 26.39 & 30.27 & 61.39 & 59.47 \\
    Prefix reranker (P-Cycle) & 50.812 & 26.05 & 30.02 & 61.05 & 58.93 \\
    TriCycleJEPA, LM only (D0) & 50.889 & 26.18 & 30.12 & 61.84 & 59.26 \\
    \textbf{TriCycleJEPA, Full (D4)} & \textbf{49.711} & \textbf{24.82} & \textbf{28.56} & \textbf{57.43} & \textbf{54.79} \\
    \bottomrule
  \end{tabular}
\end{table*}

\begin{table*}[t]
  \caption{Five-seed Human3.6M PE comparisons (mm). Each row uses the same five paired training seeds. Entries are mean $\pm$ sample SD; $\Delta$ is reference minus target. Confidence intervals are two-sided paired $t$ intervals with four degrees of freedom. D1/D4 and P/R configurations are defined in Tab.~\ref{tab:mechanism}.}
  \label{tab:seeds}
  \centering
  \small
  \setlength{\tabcolsep}{6pt}
  \begin{tabular}{lcccc}
    \toprule
    Reference $\to$ target & Reference & Target & $\Delta$ & 95\% CI of $\Delta$ \\
    \midrule
    Superman Qwen3 $\to$ Full & $51.402\pm0.202$ & $49.728\pm0.184$ & 1.674 & $[1.618,1.730]$ \\
    D1 (feedback off) $\to$ D4 (Full) & $50.291\pm0.182$ & $49.728\pm0.184$ & 0.563 & $[0.506,0.620]$ \\
    P-Cycle $\to$ R-Cycle & $50.826\pm0.179$ & $50.151\pm0.178$ & 0.675 & $[0.599,0.751]$ \\
    R-Pair $\to$ R-Cycle & $50.878\pm0.211$ & $50.151\pm0.178$ & 0.727 & $[0.662,0.792]$ \\
    \bottomrule
  \end{tabular}
\end{table*}

\subsection{Setup and Matched Comparators}
\label{sec:exp_setup}
\paragraph{Model and controls.}
Controlled runs use Qwen3-VL-8B-Instruct~\cite{bai2025qwen3vl}, the same frozen VGMT tokenizer~\cite{wang2026superman}, initial backbone weights, task inputs, training-data exposure and base optimization budget. Superman Qwen3 retains its native autoregressive decoder. Shared-front AR uses our pose-fusion frontend with CE-only training. The prefix reranker uses the P-Cycle configuration defined below. Full uses all state and training components, top-$32$ candidates and $\lambda_E=1$; the Router and frozen teachers are removed at inference. Its single-checkpoint results use the formal step-5,000 checkpoint. The additional losses and state updates are the experimental factors.

\paragraph{Tasks and metrics.}
Human3.6M~\cite{ionescu2013h36m,ionescu2011latent} PE conditions on eight RGB frames, CPN~\cite{chen2018cpn} 2-D detections and an instruction. The processor retains four RGB frames; 68 generated codes decode to eight 3-D frames (Sec.~\ref{sec:setup}). MP conditions on 16 observed 3-D poses and predicts the next 16 frames (320\,ms); MIB conditions on boundary poses and generates the intervening transition. These skeleton-conditioned tasks disable vision-specific MAFT. We report decoded-joint MPJPE in mm; MP/MIB Avg.\ aggregates the evaluated frames rather than averaging a few displayed horizons. Zero-shot 3DPW~\cite{vonmarcard2018threedpw} evaluates Human3.6M-trained models in the Human3.6M skeleton format without 3DPW training.

\paragraph{Uncertainty.}
For the four PE comparisons in Tab.~\ref{tab:seeds}, each configuration uses the same five training seeds. We report mean and sample SD across seeds, and compute each improvement from paired seed differences $d_i$. Its 95\% CI is $\bar d\pm t_{0.975,4}s_d/\sqrt{5}$. The sequence-level intervals in the factorial analysis use a different sampling unit, stated below.

\subsection{Task Accuracy and Training-Seed Variation}
\label{sec:exp_tasks}
Table~\ref{tab:matched} separates published reference results from our controlled Qwen3 runs. Full has lower error than the matched Superman baseline on all five task columns: Human3.6M PE decreases from 51.384 to 49.711\,mm, MP Avg.\ from 26.06 to 24.82\,mm and MIB Avg.\ from 30.41 to 28.56\,mm. The gains extend to zero-shot 3DPW, where MP/MIB averages decrease from 61.73/59.84 to 57.43/54.79\,mm. Full also improves over the shared-front AR model and the trained prefix reranker, connecting the result to the state-based decoder beyond the input frontend.

Across five training seeds (Tab.~\ref{tab:seeds}), Full reaches $49.728\pm0.184$\,mm versus $51.402\pm0.202$\,mm for matched Superman Qwen3. The paired gain is 1.674\,mm, with 95\% CI $[1.618,1.730]$. These are training-seed statistics; 49.711\,mm in Tab.~\ref{tab:matched} is the single-checkpoint anchor used for the subsequent decoding interventions.

\begin{table*}[t]
  \caption{Isolating code feedback and its interaction with supervision on Human3.6M (MPJPE, mm; $\downarrow$). \textbf{(a)}~Fixed Full weights; E enables energy selection, C enables CORR, and D enables committed-code input to persistent DYN. All rows update the AR prefix. \textbf{(b)}~Four separately trained models: P uses the current prefix and R a recurrent code state; Pair uses independent cross-modal predictions and Cycle composes them. All four use VM+L scoring, with rollout and its loss disabled. $I=(P_{\rm Cycle}-R_{\rm Cycle})-(P_{\rm Pair}-R_{\rm Pair})$; its 95\% CIs use paired interactions over 20 evaluation sequences.}
  \label{tab:mechanism}
  \centering
  \begin{minipage}[t]{0.50\textwidth}
    \centering\footnotesize
    \textbf{(a) Fixed-weight feedback interventions}\\[2pt]
    \setlength{\tabcolsep}{3.2pt}
    \begin{tabular}{lcccrrr}
      \toprule
      & E & C & D & PE & MP Avg. & MIB Avg. \\
      \midrule
      D0 & 0 & 0 & 0 & 50.889 & 26.18 & 30.12 \\
      D1 & 1 & 0 & 0 & 50.274 & 25.61 & 29.47 \\
      D2 & 1 & 0 & 1 & 50.052 & 25.27 & 29.08 \\
      D3 & 1 & 1 & 0 & 49.936 & 25.12 & 28.89 \\
      D4 & 1 & 1 & 1 & \textbf{49.711} & \textbf{24.82} & \textbf{28.56} \\
      D5 & 0 & 1 & 1 & 50.889 & 26.18 & 30.12 \\
      \bottomrule
    \end{tabular}
  \end{minipage}\hfill
  \begin{minipage}[t]{0.48\textwidth}
    \centering\footnotesize
    \textbf{(b) Retrained state $\times$ supervision}\\[2pt]
    \setlength{\tabcolsep}{3pt}
    \begin{tabular}{lrrr}
      \toprule
      Configuration & PE & MP Avg. & MIB Avg. \\
      \midrule
      P-Pair & 51.146 & 26.47 & 30.56 \\
      P-Cycle & 50.812 & 26.05 & 30.02 \\
      R-Pair & 50.864 & 26.11 & 30.08 \\
      R-Cycle & \textbf{50.137} & \textbf{25.43} & \textbf{29.24} \\
      \midrule
      $I$ & 0.393 & 0.260 & 0.300 \\
      95\% CI & $[.314,.472]$ & $[.185,.335]$ & $[.224,.376]$ \\
      \bottomrule
    \end{tabular}
  \end{minipage}
\end{table*}

\begin{table*}[t]
  \caption{Symmetric energy ablations at fixed Full weights. Each row lists all active energy terms; Full is the three-term fusion in Eq.~\eqref{eq:energy}. Removing a term leaves the other coefficients unchanged. PE and MP/MIB Avg. are free-generation MPJPE (mm). R@1 and NLL are separate diagnostics with a common fixed prefix/candidate pool: GT coverage is 68.42\%, misses outside the pool count against R@1, and NLL is normalized over the full code vocabulary.}
  \label{tab:energy_ablation}
  \centering
  \small
  \setlength{\tabcolsep}{8pt}
  \begin{tabular}{lrrrrr}
    \toprule
    Active energy terms & PE$\downarrow$ & MP Avg.$\downarrow$ & MIB Avg.$\downarrow$ & R@1 (\%)$\uparrow$ & NLL$\downarrow$ \\
    \midrule
    None (LM only / D0) & 50.889 & 26.18 & 30.12 & 4.23 & 4.9816 \\
    VM + L + Roll (Full) & \textbf{49.711} & \textbf{24.82} & \textbf{28.56} & \textbf{5.91} & \textbf{4.9274} \\
    L + Roll & 50.092 & 25.42 & 29.21 & 5.08 & 4.9581 \\
    VM + Roll & 49.887 & 25.09 & 28.91 & 5.47 & 4.9448 \\
    VM + L & 50.163 & 25.57 & 29.38 & 5.19 & 4.9512 \\
    \bottomrule
  \end{tabular}
\end{table*}

\subsection{Code Feedback Beyond Energy Selection}
\label{sec:exp_router}
Table~\ref{tab:mechanism}(a) holds Full's weights fixed and independently controls energy selection, joint-level CORR and committed-code input to persistent DYN. The AR prefix is updated in every row. With both feedback paths disabled, D1 still advances the state with time queries and evaluates temporary candidate rollouts; candidates do not modify its persistent state.

Energy selection alone improves PE from D0's 50.889 to D1's 50.274\,mm. Enabling both code-feedback paths further reduces it to 49.711\,mm (D4), isolating a 0.563\,mm benefit beyond energy selection. D2 and D3 show benefits from the frame-level and joint-level paths individually, and both paths give the lowest error across PE, MP and MIB. Across five seeds, the D1-to-D4 gain remains 0.563\,mm with CI $[0.506,0.620]$ (Tab.~\ref{tab:seeds}).

D5 provides a negative control: state updates remain active but energy selection is disabled. It matches D0 on all three task errors and has zero generated-code disagreement. This verifies that the state affects generation through candidate selection.

\subsection{Recurrence and Composed Supervision}
\label{sec:exp_factorial}
Table~\ref{tab:mechanism}(b) crosses the representation (prefix P or recurrent state R) with supervision (Pair or Cycle). These four configurations are separately trained with the same visible history, supervision targets, readout positions and optimization budget. All use VM+L scoring; rollout energy and its training loss are disabled. P recomputes its representation from the current prefix, while R carries committed-code updates. Pair trains independent cross-modal predictions; Cycle feeds predictions through the composed mappings in Eq.~\eqref{eq:cycles}.

With cycle supervision, recurrence improves PE from 50.812 to 50.137\,mm, versus 51.146 to 50.864\,mm under pairwise supervision. The difference of these gains is $I=0.393$\,mm. The interaction is also positive for MP (0.260\,mm) and MIB (0.300\,mm); all three 95\% paired $t$ intervals over 20 evaluation sequences lie above zero. Thus composed prediction strengthens the benefit of recurrence across all three tasks. Five-seed PE comparisons confirm a 0.675\,mm recurrence gain under Cycle (CI $[0.599,0.751]$) and a 0.727\,mm cycle gain within R (CI $[0.662,0.792]$). R-Cycle is a retrained model without rollout, distinct from switching rollout off at inference in Full.

\begin{figure*}[t]
  \centering
  \begin{tikzpicture}[font=\scriptsize]
\pgfplotsset{
  tcpanel/.style={
    scale only axis, height=2.55cm,
    tick label style={font=\scriptsize}, label style={font=\scriptsize},
    title style={font=\scriptsize\bfseries, align=center},
    tick align=outside, tick pos=left,
    axis line style={black!60}, tick style={black!60},
    grid=major, grid style={black!10}, clip=false},
}
\begin{axis}[tcpanel, name=pa, width=3.25cm,
  xmin=49.5, xmax=51.1, xtick={49.5,50,50.5,51},
  ymin=0.5, ymax=6.5, y dir=reverse, ytick={1,2,3,4,5,6},
  yticklabels={D0,D1,D2,D3,D4 Full,D5},
  ymajorgrids=false, xlabel={PE (mm) $\downarrow$},
  title={(a) Fixed-weight feedback}]
\addplot[tcstate, only marks, mark=*, mark size=1.8pt]
  coordinates {(50.889,1) (50.274,2) (50.052,3) (49.936,4) (49.711,5) (50.889,6)};
\draw[tcstate, line width=0.8pt, -{Stealth[length=3pt]}]
  (axis cs:50.274,2) -- (axis cs:49.711,5);
\end{axis}
\begin{axis}[tcpanel, name=pb, width=3.25cm,
  at={($(pa.south west)+(5.2cm,0)$)}, anchor=south west,
  xmin=-0.12, xmax=1.12, xtick={0,1}, xticklabels={Pair,Cycle},
  ymin=50.0, ymax=51.3, ytick={50,50.5,51},
  xlabel={Supervision}, ylabel={PE (mm) $\downarrow$},
  title={(b) State $\times$ supervision}]
\addplot[tcprefix, line width=0.9pt, mark=square*, mark size=1.7pt]
  coordinates {(0,51.146) (1,50.812)};
\addplot[tcstate, line width=0.9pt, mark=*, mark size=1.8pt]
  coordinates {(0,50.864) (1,50.137)};
\node[anchor=west, inner sep=1pt, text=tcprefix] at (axis cs:0.47,51.15) {Prefix P};
\node[anchor=west, inner sep=1pt, text=tcstate] at (axis cs:0.26,50.20) {Recurrent R};
\end{axis}
\begin{axis}[tcpanel, name=pc, width=4.75cm,
  at={($(pb.south west)+(6.0cm,0)$)}, anchor=south west,
  xmin=0, xmax=1.9, xtick={0,0.5,1,1.5},
  ymin=0.5, ymax=4.5, y dir=reverse, ytick={1,2,3,4},
  yticklabels={Full vs Superman Q3,Code feedback,Recurrence (Cycle),Cycles (R)},
  ymajorgrids=false, xlabel={Paired PE gain (mm) $\uparrow$},
  title={(c) Five seeds: mean gain and 95\% CI}]
\foreach \lo/\hi/\y in {1.618/1.730/1,0.506/0.620/2,0.599/0.751/3,0.662/0.792/4}{
  \edef\tmp{\noexpand\draw[tcstate,line width=1pt]
    (axis cs:\lo,\y) -- (axis cs:\hi,\y);}\tmp
}
\addplot[tcstate, only marks, mark=*, mark size=1.8pt]
  coordinates {(1.674,1) (0.563,2) (0.675,3) (0.727,4)};
\end{axis}
\end{tikzpicture}\relax
  \caption{\textbf{Controlled evidence for recurrent code commitment.} \textbf{(a)}~Feedback interventions at fixed weights (Tab.~\ref{tab:mechanism}a); the arrow connects energy-only D1 to Full D4. \textbf{(b)}~Separately trained prefix and recurrent models with Pair/Cycle supervision (Tab.~\ref{tab:mechanism}b). The larger recurrence gain under Cycle yields a positive interaction. \textbf{(c)}~Five-seed paired PE gains and 95\% confidence intervals for the four comparisons in Tab.~\ref{tab:seeds}. Panels (a,b) use single-checkpoint results; panel (c) measures training-seed variation.}
  \label{fig:evidence}
\end{figure*}
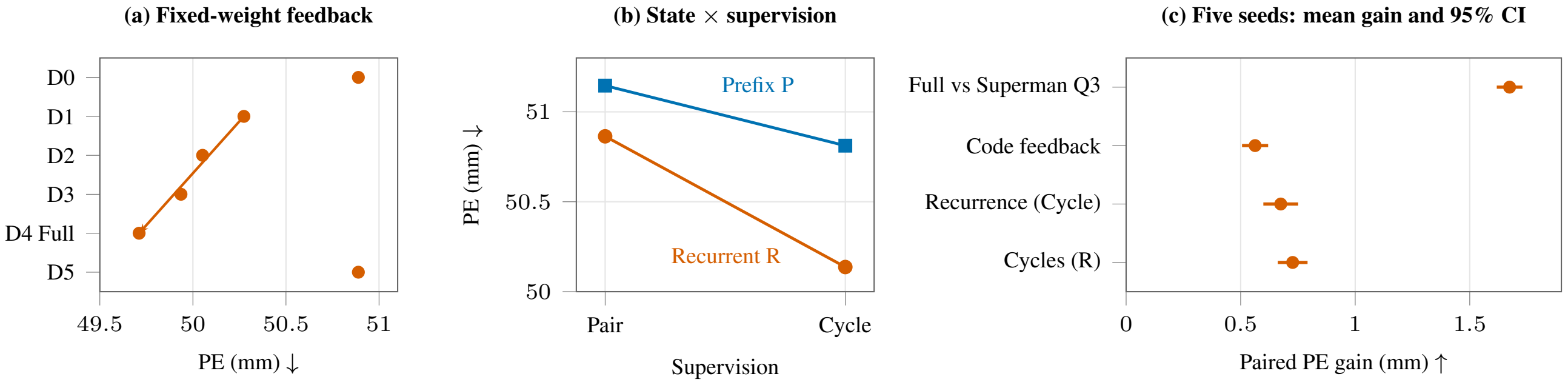

\subsection{Energy Components and Candidate Scoring}
\label{sec:exp_decoding}
Table~\ref{tab:energy_ablation} removes each energy term symmetrically from Full. All nonempty-energy rows retain code feedback, and deleting a term keeps the remaining weights unchanged. Each deletion increases PE, MP and MIB error. Removing rollout increases PE from 49.711 to 50.163\,mm; removing VM or language gives 50.092 or 49.887\,mm. Full denotes exactly VM+L+rollout in Eq.~\eqref{eq:energy}.

Candidate diagnostics hold the prefix and candidate pool fixed across rows, separately from free-generation task evaluation. Ground-truth coverage of the top-32 pool is 68.42\%; R@1 counts every fixed-prefix example, including misses outside that pool, while NLL uses the full 8,192-code vocabulary. Full improves R@1 from 4.23\% to 5.91\% and NLL from 4.9816 to 4.9274, and removing any component worsens both metrics. These measurements link the energy terms to ranking quality as well as decoded motion.

The energy weight also controls decoding behavior. At $\lambda_E=0.3,1,3$, PE is 49.843, 49.711 and 50.054\,mm, and the fraction of slots changed from the LM top-1 choice is 15\%, 31\% and 62\%. The intermediate setting gives the lowest error, supporting the default $\lambda_E=1$.

\begin{table}[t]
  \caption{Single-checkpoint representation evaluation against the original Superman reference. Probes use frozen features; future retrieval averages six directions. Early recognition specifies the fraction of the eight input frames observed. Mismatch rows swap the indicated modality.}
  \label{tab:repr}
  \centering
  \small
  \setlength{\tabcolsep}{3.2pt}
  \begin{tabular}{llcc}
    \toprule
    Analysis & Metric & Superman & \textbf{Ours} \\
    \midrule
    \multirow{3}{*}{Action probe} & Top-1 (\%) $\uparrow$ & 18.25 & \textbf{30.09} \\
     & Macro-F1 (\%) $\uparrow$ & 21.90 & \textbf{28.38} \\
     & mAP (\%) $\uparrow$ & 29.11 & \textbf{56.17} \\
    \midrule
    \multirow{3}{*}{Phase probe} & Top-1 (\%) $\uparrow$ & 26.99 & \textbf{42.45} \\
     & Macro-F1 (\%) $\uparrow$ & 20.78 & \textbf{41.57} \\
     & mAP (\%) $\uparrow$ & 31.71 & \textbf{53.49} \\
    \midrule
    \multirow{2}{*}{\shortstack[l]{Early Top-1\\(\%)}} & Action, 25\% & 12.12 & \textbf{47.06} \\
     & Phase, 50\% & 25.18 & \textbf{55.90} \\
    \midrule
    \multirow{4}{*}{\shortstack[l]{Future\\ retrieval}} & R@1 (\%) $\uparrow$ & 1.39 & \textbf{5.90} \\
     & R@10 (\%) $\uparrow$ & 17.36 & \textbf{21.53} \\
     & MRR $\uparrow$ & 0.0799 & \textbf{0.1209} \\
     & Median rank $\downarrow$ & 71.17 & \textbf{51.50} \\
    \midrule
    \multirow{4}{*}{\shortstack[l]{Mismatch\\ detection}} & AUROC, visual swap $\uparrow$ & 0.8118 & \textbf{0.8835} \\
     & AUROC, motion swap $\uparrow$ & 0.5736 & \textbf{0.8124} \\
     & AUROC, language swap $\uparrow$ & 0.8303 & \textbf{0.8436} \\
     & Localization acc.\ (\%) $\uparrow$ & 51.92 & \textbf{58.97} \\
    \bottomrule
  \end{tabular}
\end{table}

\begin{table}[t]
  \caption{Single-checkpoint cross-domain evaluation against the Superman reference on Motion-X++~\cite{zhang2025motionxpp}. Lower is better for every metric. MPJVE is in mm/frame; the remaining entries are reported on the scales of the evaluation protocol.}
  \label{tab:motionx}
  \centering
  \small
  \setlength{\tabcolsep}{6pt}
  \begin{tabular}{lcc}
    \toprule
    Metric ($\downarrow$) & Superman & \textbf{Ours} \\
    \midrule
    MPJPE & 221.657 & \textbf{200.768} \\
    Root-relative MPJPE & 210.602 & \textbf{186.082} \\
    PA-MPJPE & 178.701 & \textbf{154.452} \\
    MPJVE (mm/frame) & 62.852 & \textbf{62.586} \\
    Acceleration error & 98.920 & \textbf{98.826} \\
    Bone-length error & 83.245 & \textbf{79.871} \\
    Foot skating & 0.025 & \textbf{0.013} \\
    \bottomrule
  \end{tabular}
\end{table}

\subsection{Representation and Cross-Domain Evaluation}
\label{sec:exp_repr}
Tables~\ref{tab:repr} and~\ref{tab:motionx} retain the original single-checkpoint auxiliary evaluations against the Superman reference. Frozen-feature probes reach 56.17\% action mAP and 53.49\% phase mAP, versus 29.11\% and 31.71\%. Early recognition also improves: action Top-1 at 25\% observation is 47.06\% versus 12.12\%, and phase Top-1 at 50\% is 55.90\% versus 25.18\%. Cross-modal future retrieval averages six directions and improves R@1, R@10, MRR and median rank. Modality-swap detection improves for all three modalities, with localization accuracy rising from 51.92\% to 58.97\%.

Temporal perturbations further probe the representation: AUROC is 0.8145 for time reversal, 0.7573 for arm swapping and 0.7027 for acceleration jumps, compared with 0.5052, 0.5028 and 0.4965 for Superman. On Motion-X++~\cite{zhang2025motionxpp}, all seven reported errors decrease, including MPJPE (221.657 to 200.768), PA-MPJPE (178.701 to 154.452) and foot skating (0.025 to 0.013). These evaluations complement the matched task and mechanism comparisons with evidence of semantic, temporal and cross-domain structure.

\FloatBarrier

\section{Conclusion}
\label{sec:conclusion}

TriCycleJEPA connects autoregressive skeleton generation to an explicit human state. Frame-level transitions and joint-level corrections incorporate committed codes into the state used to evaluate subsequent alternatives. Training-only composed cycles across motion, pose-indexed appearance and temporally grounded language supervise the shared readouts, while a joint video--motion codebook and candidate-conditioned successors ground selection.

Across five training seeds, the model reaches $49.728\pm0.184$\,mm MPJPE on Human3.6M, with a paired improvement of 1.674\,mm over matched Superman Qwen3. Controlled comparisons establish gains from code feedback beyond energy-only selection and from recurrence over a prefix-based reranker. Composed prediction strengthens the benefit of recurrence across pose estimation, forecasting and in-betweening. Together, the controlled comparisons and transfer results demonstrate the value of coupling code commitment, multimodal state supervision and candidate selection for motion generation.

\clearpage

{\fontsize{8.5}{10}\selectfont

}
\end{document}